%% file: manuscript.tex
\documentclass[manuscript]{acmart}
\usepackage{amsmath}
\usepackage{booktabs}
\usepackage{makecell}

\newcommand{\pp}{\,\text{pp}}

\setcopyright{none}
\acmJournal{IMWUT}
\acmVolume{0}
\acmNumber{0}
\acmArticle{0}
\acmYear{2026}
\acmMonth{11}
\acmDOI{}
\acmPrice{}

\begin{document}

\title{Geometry-First Pretraining: Distilling Environment-Invariant Skeleton Structure into Lightweight Convolutional WiFi CSI Encoders for Cross-Environment Activity Recognition}

\author{Lei Wang}
\affiliation{%
  \institution{Dianchi College}%
  \city{Kunming}%
  \country{China}%
}
\email{20242100136@dcc.edu.cn}

\begin{abstract}
Cross-environment deployment is a central WiFi CSI bottleneck: on MMFi (27 categories, four environments), within-domain accuracy is $0.9386$ while zero-shot leave-one-environment-out (LODO) collapses to $0.2471$. A three-modality attribution localizes the failure to the CSI observation layer---action semantics are environment-invariant (skeleton $0.9973$ LODO, mmWave $0.5185$, CSI $0.2471$)---and two falsifications close the zero-label route. Our alternative is \emph{geometry-first pretraining}: regress pelvis-relative skeleton descriptors, freeze the encoder, rebind a linear readout on $K$ labeled samples. On lightweight convolutional students, a paired five-seed protocol gives $0.419$ at $K{=}10$ against $0.339$ supervised ($+8.07\pm0.20\pp$, 5/5 seeds) for pretraining-seen target-room subjects; disjoint subjects leave $+2.65\pp$. The gain is family-scoped, not capacity-scoped: a stronger ResNet2D student \emph{reverses} it ($-2.26\pm0.39\pp$, 5/5 seeds), a Transformer backbone is inconclusive, and a capacity scan confirms the sign follows family. A single 256-d model trails a five-backbone supervised ensemble by $0.38\pp$ at $K{=}10$---within a pre-registered $\pm0.5\pp$ margin, though not equivalent---exceeds it by $+1.99$ and $+4.36\pp$ at $K{=}20/40$, and reaches $0.4860$ with five distilled encoders, above the eleven-member pool ($0.4519$); the gain holds at every $K$ (Bonferroni $p\le0.017$) and target composition. The recipe: distill geometry where annotation exists; freeze; rebind the readout where it does not.
\end{abstract}


\maketitle

\section{Introduction}

WiFi CSI activity recognition degrades sharply when the sensing environment changes. On MMFi~\cite{mmfi} (27 activity categories, four environments), our strongest within-domain pipeline reaches $0.9386\pm0.0190$, yet under leave-one-environment-out (LODO) evaluation the same pipeline scores $0.2471$. The practical question that remains open is not \emph{which} aligner to use, but \emph{what signal the encoder should be trained to carry} so that a handful of target-room labels can be converted into maximal accuracy.

This paper answers that question in three moves, each backed by experiments rather than narrative.

\paragraph{Where this sits.} Cross-environment evaluation on MMFi is now an active, published protocol, and geometric supervision of the representation is not new: a pose-guided model distills visual skeletons into a mmWave encoder under leave-one-environment-out~\cite{tacmamba}, and a complex-domain front end applies a fixed orthogonal geometric decomposition and reports room-disjoint results on three datasets~\cite{tgt}. Neither occupies the setting we study---pure WiFi CSI, twenty-seven activity categories, and a target room with no labels or a handful---and Section~\ref{sec:related} maps the differences along the four axes that make cross-paper numbers non-comparable (modality, supervision form, label budget, task type). We therefore claim neither the protocol nor the geometric principle, but the intersection: a measured attribution of where the collapse lives, two falsifications that close the zero-label route, and a pretraining objective that is the first to be shown to raise the efficiency of the few labels that remain.

\subsubsection*{Move 1: attribute the collapse (Section~\ref{sec:attribution})}
We evaluate three sensing modalities on the \emph{same} subjects, sessions, and evaluation protocol. Ground-truth skeleton descriptors are nearly perfectly environment-invariant ($0.9973$ LODO, gap to within-domain $0.0007$); mmWave radar retains more than half its accuracy ($0.5185$, gap $0.0962$); WiFi CSI collapses ($0.2471$, gap $0.6915$). Action semantics, as carried by body geometry, are environment-invariant; the collapse lives entirely in the CSI observation layer---the multi-path mapping between body movement and subcarrier response. We further show that \emph{no zero-label route crosses this wall}: (i) zero-label distillation of the geometric signal into the CSI encoder fails ($0.1663$ vs.\ a pre-registered bar of $0.2971$; a plain-CE transfer control scores $0.0047$); and (ii) an external, peer-reviewed state-of-the-art backbone (WiFlexFormerDAT~\cite{datta}) lands in the same zero-label collapse band as our matched supervised control ($0.1713$ vs.\ $0.1745$), with its domain-adversarial objective adding only $+0.4\pp$ at $K{=}10$. These two falsifications, obtained independently, motivate the design: the geometric prior must be installed \emph{before} the $K$-shot binding, and labels are spent only on binding it to the target room.

\subsubsection*{Move 2: the method (Section~\ref{sec:method})}
\emph{Geometry-first pretraining.} We pretrain the CSI encoder (InstanceNorm backbone, 256-d output) on the \emph{source} environments to regress pelvis-relative 119-d skeleton descriptors---joint positions (51-d), per-joint spatial spread (51-d), and joint velocities (17-d). This objective needs no class labels and no target data; it reshapes the encoder's feature space so that its dominant directions encode body geometry rather than room-specific multi-path fingerprints. At deployment, the encoder is frozen and a logistic-regression head is fitted on $K$ labeled target-room samples under a locked few-shot protocol (support-fitted scaling, full-query evaluation).

\subsubsection*{Move 3: the results (Section~\ref{sec:results})}
Under a paired, same-architecture, same-budget design over five encoder seeds, the distilled encoder beats the supervised control by $+8.07\pm0.20\pp$ at $K{=}10$ (5/5 seeds same direction; per-seed gains $+7.85$ to $+8.39\pp$; paired $t$ $p<0.001$). Against a five-backbone supervised ensemble (2560-d) that we re-measure under our own locked protocol, the single 256-d distilled encoder trails it by $0.38\pp$ at $K{=}10$---a gap inside the pre-registered $\pm0.5\pp$ margin that does not support an equivalence claim---and exceeds it by $+1.99\pp$ and $+4.36\pp$ at $K{=}20/40$ (Section~\ref{sec:results:anchor}). The gain is significant at every $K\in\{1,5,10,20,40\}$ (Bonferroni-adjusted $p\le0.017$), and an ablation over the geometric target's composition (position only / no velocity / full) shows that \emph{any} geometric supervision dominates the supervised control, with velocity and spatial spread contributing $+1.0$ and $+1.5\pp$ respectively.

\subsubsection*{Contributions}
\begin{enumerate}
\item \emph{A three-modality attribution} that localizes the cross-environment collapse to the CSI observation layer, with matched subjects and protocol across skeleton/mmWave/CSI (Section~\ref{sec:attribution}).
\item \emph{Two independent falsifications} of the zero-label route, including an external bridge that runs a peer-reviewed SOTA backbone (DATTA/WiFlexFormer~\cite{datta}) under our locked protocol (Section~\ref{sec:bridge}).
\item \emph{Geometry-first pretraining + few-shot rebinding}, with a paired 5-seed evaluation showing $+8.07\pm0.20\pp$ at $K{=}10$ on lightweight convolutional students, within $0.38\pp$ of a five-backbone supervised ensemble at $K{=}10$ and ahead of it by $+1.99/+4.36\pp$ at $K{=}20/40$, and a composability test in which five stacked distilled encoders ($0.4860$ at $K{=}10$) exceed an eleven-member supervised pool ($0.4519$) (Section~\ref{sec:results}). The same recipe reverses on a stronger ResNet2D reference and is inconclusive on a Transformer backbone, so we state the gain as family-scoped rather than universal (Section~\ref{sec:discussion:sign}).
\item \emph{A target-composition ablation} and a full $K$-curve showing the gain activates from $K{=}5$ onward---the deployment-relevant operating point (Sections~\ref{sec:results}).
\item \emph{A pre-registered controlled test} of the fixed geometric-transform alternative, which fails all three of its decision bars on our protocol---locating the transferable structure in \emph{learned} semantic geometry rather than in an orthogonal decomposition of the signal (Section~\ref{sec:helmert}).
\end{enumerate}

Throughout, we follow a fixed evidentiary discipline: pre-registered decision bars written into the scripts before execution, paired designs at matched budgets, and negative results reported at the same prominence as positive ones.

\paragraph{Ethics statement.} The recordings we analyze were collected by the original MM-Fi investigators under review and approval of the Nanyang Technological University Institutional Review Board (NTU IRB-2022-1067); 40 adult volunteers participated voluntarily with signed informed consent, and the released data are de-identified by facial blur. Our study is a secondary analysis of that publicly released dataset: we collected no new data on human participants, obtained no access to personally identifiable information, and used the released recordings only for the evaluations reported here. We distribute derived features, metrics, and code only---never raw recordings or participant identifiers---and refer to the primary dataset publications~\cite{mmfi} for the full collection procedures, participant recruitment, consent, and ethics review.

\section{Related Work}\label{sec:related}

\textbf{Cross-environment WiFi sensing.} Alignment objectives (MMD~\cite{dan}, CORAL~\cite{coral}, adversarial~\cite{dann,cdan}, IRM~\cite{irm}) have been applied to cross-domain CSI with reported gains on same-source benchmarks, but those gains are reported under same-source splits rather than the leave-one-room-out protocol studied here, so the numbers are not comparable. Closest in method, DATTA~\cite{datta} combines domain-adversarial training with test-time adaptation on WiFlexFormer~\cite{wiflexformer}. Its primary benchmark is Widar3.0-G6D (6 gestures) under a joint room$+$subject shift, where the reported baseline (with standard augmentation) reaches F1 $49.3\%$ and the full DATTA stack $68.1\%$. The same paper additionally reports MM-Fi results on a 6-activity subset under a joint environment$+$participant shift: the non-adaptive backbone scores ACC $22.7\%$/F1 $20.3\%$ and the full DATTA stack ACC $31.7\%$/F1 $33.0\%$---i.e. an external peer-reviewed system reaches only $22.7\%$ on a 6-class MM-Fi cross-domain task, which corroborates our own zero-label collapse from an independent direction. Because the protocol and class count differ, we compare architecturally rather than by absolute numbers (Section~\ref{sec:bridge}). Engineering benchmarks such as RuView~\cite{ruview} report the same qualitative picture on MMFi itself---zero-shot cross-room posture near $10\%$ and 27-class action recognition at $10\%$ zero-shot, with a 50-sample in-room calibration knee recovering pose to ${\sim}70\%$---concluding that ``few-shot calibration, not zero-shot invariance, is the deployment answer,'' which converges with our thesis. Our work differs in protocol (27 classes, LODO, non-transductive) and in contribution: we do not propose a new aligner but identify the \emph{pretraining signal} that makes few labels most effective.

\textbf{Knowledge distillation.} Classic distillation transfers class knowledge from a teacher to a student~\cite{kd}. Here the teacher is \emph{cross-modal and label-free}: skeleton descriptors, computed from motion-capture annotations available in source environments only~\cite{mmfi}, supervise the CSI encoder's representation. The distillation is a \emph{pretraining} stage whose value is realized only after $K$-shot binding---zero-label, the distilled encoder remains inside the collapse wall (Section~\ref{sec:results:stack}).

\textbf{Few-shot adaptation, and the closest external parallel.} ProtoNet-style heads~\cite{protonet} and fine-tuning are the standard answers to a handful of target samples; our own controlled comparison finds that freezing the encoder and fitting a logistic-regression head dominates both under matched budgets (Section~\ref{sec:results}). The closest external parallel is ReWiS~\cite{rewis}: a reservoir over Widar3.0 CSI (22 gesture classes) adapting only a lightweight readout on the frozen reservoir for $K\in\{1,3,5,10,20,50,100,200\}$ target labels---isomorphic to ours (frozen representation, trainable readout), and we say so rather than claim the mechanism. Under its five-factor leave-one-value-out protocol (room, identity, receiver, face, torso) it reports macro-F1 $89.2$ in-domain and $82.0$ cross-domain (room $77.7$, identity $81.2$); readout adaptation lifts the cross-domain mean to $84.4$ at $K{=}20$ and $88.5$ at $K{=}200$, room to $82.8$. Our contribution is therefore not the mechanism but \emph{the first systematic $K$-shot rebinding curve on the MM-Fi 27-class, four-environment LODO protocol}: a different dataset and task (27 activity categories vs.\ 22 gestures), a different protocol (four-environment LODO vs.\ five-factor leave-one-value-out whose room factor is a true leave-one-room-out), and a different source of gain---geometric distillation pretraining, an orthogonal dimension, with paired five-seed statistics ($+8.07\pm0.20\pp$, $5/5$ seeds, $p<0.001$) and a composability test against an eleven-member supervised pool.

\textbf{Geometry as the invariant, and where it is already exploited.} Our narrow claim---no prior work distills skeleton geometry into a CSI encoder as a \emph{pretraining} objective and quantifies its effect on cross-environment few-shot binding under a locked protocol---is an intersection of occupied territories, not empty space: Tac-Mamba~\cite{tacmamba} already supervises a radio model with synchronized visual skeletons, TGT~\cite{tgt} already applies a fixed, non-learnable orthogonal Helmert center--trajectory transform to complex-domain CSI, and Person-in-WiFi 3D~\cite{piwifi3d} already trains a pure-WiFi encoder toward 3D pose and mesh targets in a within-domain multi-person setting. We occupy the point where these meet: geometric supervision of a \emph{CSI} encoder, a cross-environment protocol, and a few-shot binding readout. TGT's room-disjoint results support our premise rather than contradict it: with the decomposition, $92.83\pm0.35\%$ on its self-collected 7/3/4-room split, $90.44\pm1.02\%$ on EHUNAM, and $72.14\pm1.41\%$ on Widar3.0 (rooms 1$+$3 train, room 2 test, six gestures); removing the transform collapses these to $64.93\%$, $70.69\%$, and $60.02\%$, i.e.\ $+12.1\pp$ on Widar3.0. Geometry thus already helps in the complex CSI domain, and the complex domain is not itself the obstacle---consistent with our attribution of the collapse to the readout (Section~\ref{sec:attribution}). We have not reproduced the Helmert transform under our MM-Fi protocol (Limitations).

\textbf{The MM-Fi cross-environment landscape.} The four-environment protocol is active ground and we claim no priority on it: EchoCSI~\cite{echocsi} formalizes MM-Fi's leave-one-environment-out protocol (LOEO---the same design we denote LODO; we keep the source naming when citing others) as $4$ folds $\times$ $3$ seeds (12 runs), and Tac-Mamba~\cite{tacmamba} reports on it directly---a pose-guided cross-modal state-space model with trust-aware gating ($0.86$M parameters, $1.89$ms inference) over mmWave point clouds, trained by cross-modal distillation from a synchronized visual skeleton (maskable at inference), whose Table~6 means are $87.36\pm0.58\%$ radar-only and $95.31\pm0.30\%$ multimodal across E01--E04. DUAL-Net~\cite{dualnet} runs the same LODO on MM-Fi over $9$ gesture classes but needs an RGB clip of the target user, scoring a mean $94.83\%$ against SenseFi's $80.48\%$. RFusion~\cite{rfusion} targets few-shot recognition, but its $K\in\{1,2,4\}$ experiments are on XRF55 and its MM-Fi runs are per-scene, not cross-environment. A MobiSys~2026 system learns a video-to-RF mapping from $9787$ synchronized video--WiFi pairs in three environments and trains its activity classifier on \emph{synthesized} CSI, testing only on real CSI~\cite{mobisys26}: $94.1\%$ single-domain and $69.7\%$ on an unseen environment on MM-Fi (MMFI-4D). Note what this protocol assumes: the training signal for the target room is a video of that room, and the class labels come with it. Our setting withholds the target room entirely---no video, no synthetic CSI, and at most $K$ labeled CSI samples---so the two rows differ in the target-label budget in a way that is not visible in the accuracy column.

EchoCSI~\cite{echocsi} also bounds that axis in a way we adopt as a difficulty argument: ``MM-Fi's four environments share the same laboratory floorplan, so they are closer in multipath geometry than, e.g.\ a lab vs.\ a home; our cross-environment claims are therefore about furniture/layout-level shift within one building, not generalization across arbitrary buildings.'' Read inside that scope, our numbers describe \emph{pure RF}, 27 dynamically varying activity categories, and a layout-level shift---a regime in which the richest supervision in this literature is absent by construction. Low absolute accuracy is then a joint property of setting and modality, not a defect of the method; the informative quantity is the \emph{efficiency} with which a few target-room labels become accuracy (Section~\ref{sec:results}).

\begin{table}[!t]
\centering
\caption{Cross-environment numbers are not directly comparable: the rows differ in modality, supervision form, label budget, and task type.}
\label{tab:protocol}
\footnotesize
\renewcommand{\arraystretch}{0.92}
\setlength{\tabcolsep}{3pt}
\begin{tabular}{@{}llcll@{}}
\toprule
Work & Dataset \& classes & Environment axis & Target labels & Reported accuracy under that protocol \\
\midrule
Tac-Mamba (multi-modal)~\cite{tacmamba} & MM-Fi, 27 cls & LOEO, 4 folds & class $+$ visual skeleton & $95.31\pm0.30\%$ \\
Tac-Mamba (radar only)~\cite{tacmamba} & MM-Fi, 27 cls & LOEO, 4 folds & class only (mmWave) & $87.36\pm0.58\%$ \\
DUAL-Net~\cite{dualnet} & MM-Fi, 9 gestures & LODO & class $+$ target-user RGB & $94.83\%$ \\
MobiSys'26 (video-to-RF)~\cite{mobisys26} & MM-Fi, 27 cls & unseen environment & class (video-synthesized CSI) & $69.7\%$ \\
ReWiS (room factor)~\cite{rewis} & Widar3.0, 22 gest. & LOVO, room & class (readout adapt.) & $82.8\%$ \\
TGT~\cite{tgt} & Widar3.0, 6 gest. & room-disjoint & class & $72.14\%$ \\
EchoCSI-H~\cite{echocsi} & MM-Fi, 27 cls & LOEO, 12 runs & n/a (generation) & $0.241$ SSIM \\
\midrule
Ours (zero-label) & MM-Fi, 27 cls & LODO & none & $0.2471$ \\
Ours ($K{=}10$) & MM-Fi, 27 cls & LODO & $10$ per class & $0.4192$ \\
\bottomrule
\end{tabular}
\end{table}

Table~\ref{tab:protocol} is a protocol map, not a leaderboard: the rows differ along four axes we cannot align---modality (mmWave, video-derived CSI, pure CSI), supervision form (synchronized skeleton, target-user RGB, synthetic CSI, label-free geometry), target-label budget (full labels, none, $K{=}10$), and task type (EchoCSI scores target SSIM, not accuracy). Only one comparison is meaningful under a common protocol, and it is the one we make: at matched architecture, budget, and supervision form, the distilled encoder beats the supervised control by $+8.07\pm0.20\pp$ at $K{=}10$ (Section~\ref{sec:results:stack}).

\section{Where the Collapse Lives: Three-Modality Attribution}\label{sec:attribution}

\subsection{Setup}
All three probes use MMFi~\cite{mmfi}: 27 activity classes, 4 environments, identical subject splits and LODO folds. ``Within-domain'' trains on a random subject split of all environments; ``LODO'' trains on 3 environments and tests on the held-out one. The CSI pipeline is our strongest IN backbone (BN$\to$InstanceNorm2d~\cite{instancenorm} ResNet2D~\cite{resnet} on the BVP-magnitude cache, per-sample normalization), whose LODO accuracy $0.2471$ (5 seeds) is the reference point we measure here and use throughout. The paired experiments of Section~\ref{sec:method} use a deliberately lighter purpose-built student encoder instead; the two anchors are reported side by side and never mixed in any comparison. Two properties of this protocol govern how our numbers should be read. First, the environment axis is a \emph{layout-level} shift within one laboratory floorplan rather than a change of building---EchoCSI~\cite{echocsi} makes this explicit---so ``environment-invariant'' here means invariant to furniture and layout, the harder regime for high-dynamic-range activities. Second, the modality is pure RF: no synchronized skeleton, target-user video, or synthetic CSI is available at test time, so the supervision the strongest cross-environment systems draw on is unavailable to us by construction. Our absolute numbers are therefore low by the joint effect of setting and modality (Section~\ref{sec:related}); what we optimize is label efficiency, not peak accuracy.

\subsection{The spectrum}
\begin{figure}[!t]
\centering
\includegraphics[width=0.55\columnwidth]{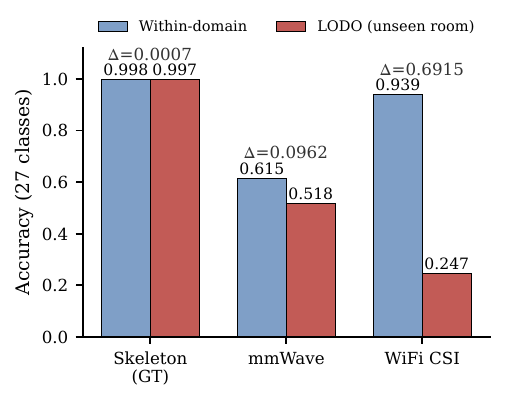}
\caption{Three-modality attribution on identical samples and protocol (27 activity categories). Action semantics are environment-invariant: ground-truth skeleton descriptors lose $0.0007$ under LODO. mmWave radar loses $0.0962$. WiFi CSI loses $0.6915$. The cross-environment collapse is specific to the CSI observation layer.}
\label{fig:spectrum}
\end{figure}

\textbf{Skeleton (ground truth).} We extract pelvis-relative 119-d descriptors per frame: 3D joint positions (17 joints $\times$ 3), per-joint spatial spread (51-d), and joint velocities (17-d)---the same descriptor later used as the distillation target. A linear-probe classifier on these descriptors reaches $0.9980$ within-domain and $0.9973$ under LODO (per-environment $0.9962/0.9992/0.9952/0.9987$)---a gap of $0.0007$. Body-geometry semantics do not depend on the room.

\textbf{mmWave radar.} Under the same folds, an mmWave radar pipeline scores $0.6147$ within-domain and $0.5185$ under LODO (gap $0.0962$). Radar observations degrade with the environment but retain most of the geometric signal.

\textbf{WiFi CSI.} The strongest CSI pipeline scores $0.9386$ within-domain but $0.2471$ under LODO (gap $0.6915$). The failure is therefore not a matter of insufficient model capacity or an unlucky split: the CSI observation layer entangles body geometry with room multi-path structure, and the room component dominates the semantic one.

\subsection{Two falsifications of the zero-label route}
If geometry is the invariant, the natural hope is to install it \emph{without} target labels. Two independent attempts falsify this:
\begin{enumerate}
\item \emph{Zero-label distillation} (this paper, control experiment): pretraining the encoder to regress skeleton descriptors and evaluating \emph{without} any target labels yields $0.1663$ (5-seed mean over 4 folds)---far below the pre-registered bar of $0.2971$ ($0.2471+5\pp$). A plain-CE transfer control---the same encoder trained with CE on source classes and evaluated through its own softmax head rather than a re-fit probe---scores $0.0047$, below the 27-class chance rate of $0.037$: the transferred head's argmax concentrates on a few room-entangled logits, so the transferred head itself carries nothing across the room boundary (a per-class score breakdown is in the archive). Read out through a re-fit linear probe instead, the same CE-trained representation (identical recipe) reaches ${\approx}0.175$ (Section~\ref{sec:results:stack}). Neither route crosses the wall zero-label: the geometric signal, though present in the distilled features, cannot be \emph{read out} without binding.
\item \emph{External bridge}: a peer-reviewed SOTA backbone with built-in domain-adversarial adaptation, run under our locked protocol, scores $0.1713$ zero-label (below our backbone's $0.2471$), and its adaptation objective adds only $+0.4\pp$ at $K{=}10$ (Section~\ref{sec:bridge}).
\end{enumerate}
The zero-label ceiling is consistent across encoders and objectives ($0.13$--$0.25$): the environment has destroyed the readout, and no source-only objective restores it. \emph{A few labels are necessary}; which pretraining makes them count is the subject of this paper.

\section{Geometry-First Pretraining}\label{sec:method}

\subsection{Target descriptor}
For each frame with skeleton annotation, we compute a 119-d pelvis-relative descriptor:
\begin{itemize}
\item \textbf{Position} (51-d): 17 joints $\times$ 3, the per-segment mean of pelvis-relative joint coordinates (pelvis subtracted frame-wise), encoding average pose relative to the body center (which already removes absolute room position and height);
\item \textbf{Spread} (51-d): the per-joint 3D standard deviation of the pelvis-relative coordinates over the segment's frames, encoding limb configuration and motion extent;
\item \textbf{Velocity} (17-d): the per-joint mean speed over consecutive frames, encoding motion dynamics.
\end{itemize}
The pelvis-relative framing is deliberate: it removes the largest room-dependent component (where the person stands) before any learning happens.

\subsection{Pretraining}
The student is an encoder purpose-built for this study: four $3{\times}3$ convolutional blocks (32/64/128 channels) with InstanceNorm2d~\cite{instancenorm} and ReLU, adaptive average pooling, and a linear projection to a 256-d representation. It is deliberately lighter than a ResNet2D reference backbone we also evaluate under the same protocol (zero-label LODO $0.2471$), so that the distilled student and the supervised control share identical capacity for a fair paired comparison; the consequence is that this encoder's own zero-label accuracy ($0.1745$ for the supervised control, Section~\ref{sec:results:stack}) sits below the ResNet2D reference. The two anchors therefore come from different encoders and are reported side by side but never mixed in any comparison. The student is trained on the \emph{source} environments (3 of 4, per LODO fold) with an MSE regression loss from a single linear head ($256{\to}119$) to the z-scored 119-d descriptor; no class labels are used in this stage. Training uses 30 epochs of AdamW (lr $10^{-3}$, batch 64) without data augmentation; the supervised control uses the identical recipe with the regression head replaced by a 27-way classification head. After pretraining, the regression head is discarded and the encoder is frozen.

\subsection{K-shot rebinding}
At deployment, $K$ labeled samples per class are drawn from the target environment; all remaining target samples are queries (full-query protocol). Features are standardized with statistics fitted on the support set only; a logistic-regression head ($C{=}1.0$, lbfgs, $\texttt{max\_iter}{=}200$) is fitted on the support features. The protocol is fixed and locked for every experiment reported here (5 trials per cell, RNG seeded per fold), and every comparison in this paper is \emph{paired}: same support sets, same trials, same evaluation run.

\subsection{Why this should work}
The supervised control (same architecture, same budget, trained with CE on source classes) produces features whose dominant directions encode \emph{class-discriminative, room-entangled} structure: they separate the 27 classes within the source rooms, but the room component dominates the geometry component across rooms. The distilled encoder is never asked to separate classes; it is asked to \emph{predict body geometry}, so its feature space is organized around the one signal that survives the room change (Fig.~\ref{fig:spectrum}). The $K$ labels then need only to rotate/calibrate a linear readout on top of an already-geometric space---a much smaller ask than re-learning class boundaries through room noise.

\section{Experiments}\label{sec:results}

\subsection{Setup}
MMFi, 27 activity categories (14 daily activities and 13 rehabilitation exercises), 4 environments, 40 subjects, BVP cache $(N,1,114,33,25)$, per-sample normalization. Every cell of every table in this section uses the locked protocol of Section~\ref{sec:method}. Unless noted otherwise, comparisons are paired and evaluated over 5 encoder seeds (init + shuffle randomness); the external bridge and the single-seed probes are run once under the same locked protocol and marked in their captions. Trial-level randomness follows the locked RNG discipline. Pre-registered decision bars were written into the scripts before execution; we report verdicts as decided, including the controls that failed.

\paragraph{Reproducibility artifact.} Every measurement this paper produces is backed by per-run archives in a single self-checking artifact attached to this submission; the only numbers not regenerated here are the literature values of Table~\ref{tab:protocol}, which are quoted from the cited papers. The artifact carries the locked-protocol scripts, the per-run result archives behind every table and figure, a SHA-256 manifest of every archived file, and a one-command checker that re-derives the headline statistics---the $+8.07\pp$ paired gain, the strict cross-subject residual, and the pre-registered TOST verdict against the ensemble anchor---directly from the archived JSON, while auditing the archive for parse errors, line-ending drift, hash mismatches, and any residual identifying string. The checker runs offline on a clean checkout (Python~3 with NumPy and SciPy); the frozen feature caches it consumes are regenerable by the included scripts, so no raw recordings are redistributed.

\paragraph{Use of generative AI} Generative AI tools were used in two disclosed roles. First, they assisted with writing and refactoring the analysis code and with drafting and tightening portions of this manuscript, including passages in the Related Work section and the wording of tables, figures, and captions. Second, they were used to check the internal consistency of the reported numbers against the archived result files. Every generated artifact was reviewed and verified by the authors before use: all reported measurements were re-derived from the archived JSON by the accompanying checker, and all text was read and approved by the authors. The authors take full responsibility for the content of this manuscript, for the correctness of the reported results, and for any errors it may contain.

\subsection{Paired stacking control (5 seeds)}\label{sec:results:stack}
The make-or-break question: at equal architecture, equal data, equal $K$-shot budget, does geometric pretraining help? Two arms, identical except for the pretraining objective:
\begin{itemize}
\item \textbf{sup}: CE-trained on source classes (the standard supervised arm);
\item \textbf{distill}: skeleton-geometry MSE-pretrained, then the same $K$-shot rebinding.
\end{itemize}

\begin{table}[!t]
\centering
\caption{Paired 5-seed results at $K{=}10$ (mean $\pm$ std across encoder seeds; per-environment rows vary seeds within that environment, the Overall row varies seeds of the four-environment mean). Gains are paired per seed; the $n{=}20$ Wilcoxon test pools seed$\times$environment pairs and is exploratory only---the pairs share encoder seeds and are not independent; the confirmatory test is the seed-level paired $t$ ($n{=}5$).}
\label{tab:main}
\footnotesize
\setlength{\tabcolsep}{4pt}
\begin{tabular}{@{}lccc@{}}
\toprule
 & \multicolumn{3}{c}{$K{=}10$ accuracy (5-seed mean $\pm$ std)} \\
\cmidrule(l){2-4}
Env & sup & distill & gain \\
\midrule
env0 & $0.4114\pm0.0048$ & $0.4907\pm0.0056$ & $+7.93\pp$ \\
env1 & $0.3249\pm0.0032$ & $0.4170\pm0.0065$ & $+9.21\pp$ \\
env2 & $0.3029\pm0.0060$ & $0.3742\pm0.0061$ & $+7.13\pp$ \\
env3 & $0.3149\pm0.0025$ & $0.3950\pm0.0056$ & $+8.01\pp$ \\
\midrule
Overall & $0.3385\pm0.0022$ & $\mathbf{0.4192\pm0.0016}$ & $+8.07\pp$ \\
\bottomrule
\end{tabular}
\end{table}

The pre-registered bar was: mean per-seed paired gain $\ge+3\pp$ and paired $t$-test $p<0.05$ ($n{=}5$). The result clears it by nearly $3\times$: per-seed gains are $+8.39/+7.85/+8.02/+7.89/+8.21\pp$ for seeds 0--4 (5/5 same direction, spread $0.54\pp$), paired $t$ $p<0.001$ ($n{=}5$), and an exploratory Wilcoxon over the 20 seed$\times$environment pairs $p<0.001$ (Table~\ref{tab:main}). Seed-level std of the distilled arm is $0.16\pp$---small, and the gain is extremely stable.

\textbf{Zero-label readout remains dead.} Without any target labels, the distilled encoder scores $0.1663$ (5-seed mean over folds) vs.\ $0.1745$ for the supervised control---both inside the collapse wall (below the ResNet2D reference's $0.2471$, as expected for the lighter paired encoder of Section~\ref{sec:method}), and distillation provides \emph{no} free-lunch improvement. The geometric prior pays off only after binding. This matters as much as the positive result: the mechanism is better \emph{binding efficiency}, not zero-shot transfer, which keeps the claim honest against the two falsifications (Section~\ref{sec:attribution}).

\textbf{Subject axis.} The main protocol leaves subjects in: target-room subjects also appear in the source pretraining data. Under a strict subject-disjoint variant (support drawn from one half of the target room's subjects, query from the other half; 5 encoder seeds), the distilled encoder drops to $0.2106\pm0.0016$ against $0.1840\pm0.0010$ for its control---the residual gain $+2.65\pm0.10\pp$ persists in 5/5 seeds, but most of the headline advantage assumes target-room subjects seen in pretraining (Section~\ref{sec:results:stack}; Deployment recipe; Limitations).

\subsection{Against supervised ensembles}\label{sec:results:anchor}
The reference points are two supervised ensembles that we measure ourselves under the same locked protocol as everything else in this paper: a five-backbone ensemble (five ResNet2D seeds, features concatenated to 2560-d) and an eleven-member pool (those five plus three further architectures at two seeds each). The five-backbone ensemble scores $0.4230$ / $0.4991$ / $0.5886$ at $K{=}10/20/40$; the eleven-member pool raises the curve further ($0.4519$ at $K{=}10$, $0.5324$ at $K{=}20$, no saturation). Both are re-measured by a script included in the artifact, so no number in this section is imported from another study; we report against both points and claim nothing beyond them.

\begin{table}[!t]
\centering
\caption{Single distilled encoder vs.\ 5-backbone supervised ensemble (2560-d).}
\label{tab:anchor}
\footnotesize
\begin{tabular}{@{}lrrr@{}}
\toprule
 & $K{=}10$ & $K{=}20$ & $K{=}40$ \\
\midrule
5-bb supervised ensemble (2560-d) & $0.4230$ & $0.4991$ & $0.5886$ \\
Distill-pretrained single (256-d) & $0.4192$ & $\mathbf{0.5190}$ & $\mathbf{0.6322}$ \\
\quad gain vs.\ ensemble & $-0.38\pp$ & $+1.99\pp$ & $+4.36\pp$ \\
\bottomrule
\end{tabular}
\end{table}

\begin{figure}[!t]
\centering
\includegraphics[width=0.55\columnwidth]{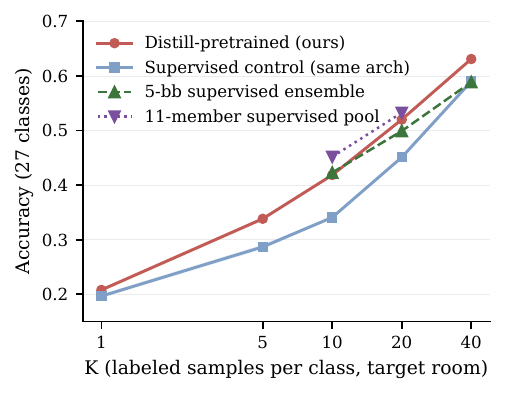}
\caption{$K$-shot curves (mean $\pm$ std across 5 encoder seeds) under the locked protocol. The distilled encoder dominates the supervised control at every $K$, trails the 5-backbone supervised ensemble by $0.38\pp$ at $K{=}10$ (inside a pre-registered $\pm0.5\pp$ margin, though not an equivalence claim), and exceeds it from $K{=}20$.}
\label{fig:kcurve}
\end{figure}

At $K{=}10$ the single distilled encoder sits $0.38\pp$ below the five-member ensemble---inside the preregistered $\pm0.5\pp$ margin, but a one-sample TOST against the ensemble anchor does not reach equivalence ($p{=}0.106$), so we do not claim that the single model \emph{matches} the ensemble; the measured gap is reported instead. From $K{=}20$ the single encoder pulls ahead, with the gap \emph{growing} in $K$ ($+1.99\pp$ at $K{=}20$, $+4.36\pp$ at $K{=}40$; Table~\ref{tab:anchor}, Fig.~\ref{fig:kcurve}); the eleven-member pool remains above the single encoder at $K{\le}20$. We read the two levers as orthogonal. Pool size is a variance-reduction lever over room-entangled class spaces (growing the pool from five to eleven members adds $+2.9\pp$ at $K{=}10$); geometric pretraining is a \emph{per-encoder quality} lever: the same supervised scaling curve starts at $0.3707$ for a single member (measured by the same script), whereas our single distilled encoder reaches $0.4192$---one geometry-first encoder is worth roughly four to five supervised ones. The deployment claim of the single model: $10\times$ fewer head inputs and $5\times$ fewer encoders to deploy than the five-member anchor. Section~\ref{sec:results:ens} verifies composability directly by stacking distilled encoders.

\subsection{Composing the levers: five distilled encoders}\label{sec:results:ens}
If per-encoder quality and pool size are orthogonal, stacking distilled encoders should dominate stacking supervised ones at equal member count---and possibly the largest supervised pool. We concatenate the five cached per-seed distilled encoders (5$\times$256$=$1280-d) and evaluate under the same locked protocol, with the five supervised seeds as the homogeneous control.

\begin{table}[!t]
\centering
\caption{Ensembles under the locked protocol. Rows 1--2 are supervised pools we measure ourselves (the 11-member pool is reported at $K{=}10/20$ only); rows 3--4 are the same-architecture 5-seed ensembles (features concatenated to 1280-d, identical support draws per $K$). All four rows are produced by scripts included in the artifact.}
\label{tab:ens}
\footnotesize
\begin{tabular}{@{}lrrr@{}}
\toprule
 & $K{=}10$ & $K{=}20$ & $K{=}40$ \\
\midrule
11-member sup pool & $0.4519$ & $0.5324$ & --- \\
5-member sup ensemble (2560-d) & $0.4230$ & $0.4991$ & $0.5886$ \\
5$\times$sup, same-arch (control) & $0.4425$ & $0.5436$ & $0.6431$ \\
5$\times$distill, same-arch (ours) & $\mathbf{0.4860}$ & $\mathbf{0.6001}$ & $\mathbf{0.7121}$ \\
\bottomrule
\end{tabular}
\end{table}

Three readings (Table~\ref{tab:ens}). First, the composition gain is large: at equal member count and identical support draws, five distilled encoders beat five supervised ones by $+4.35\pp$ at $K{=}10$ ($0.4860$ vs.\ $0.4425$; 4/4 environments same direction). Second, the stacked distilled ensemble exceeds the eleven-member supervised pool at every reported $K$ ($+3.41\pp$ at $K{=}10$, $+6.77\pp$ at $K{=}20$, and $0.7121$ at $K{=}40$ where the pool is unreported): the two levers do not merely coexist---they compound. Third, both of our ensembles consume the same class-label budget (geometry supervision is label-free), so the entire gain comes from what the encoders were asked to carry. This closes the loop opened in Section~\ref{sec:results:anchor}: geometry-first pretraining raises the whole diversity-scaling curve rather than trading off against it.

\subsection{The full K-shot curve}\label{sec:results:kcurve}

\begin{table}[!t]
\centering
\caption{Paired gains at every $K$ (accuracy as mean $\pm$ std across 5 encoder seeds; paired $t$-test over seeds).}
\label{tab:kcurve}
\footnotesize
\begin{tabular}{@{}lrrrrr@{}}
\toprule
$K$ & 1 & 5 & 10 & 20 & 40 \\
\midrule
sup & $0.1967{\pm}0.0039$ & $0.2869{\pm}0.0048$ & $0.3409{\pm}0.0027$ & $0.4510{\pm}0.0014$ & $0.5899{\pm}0.0011$ \\
distill & $0.2080{\pm}0.0034$ & $0.3384{\pm}0.0037$ & $0.4185{\pm}0.0029$ & $0.5201{\pm}0.0027$ & $0.6310{\pm}0.0027$ \\
gain (\pp) & $+1.13$ & $+5.15$ & $+7.76$ & $+6.91$ & $+4.11$ \\
$p$ & $.0033$ & $<10^{-4}$ & $<10^{-5}$ & $<10^{-5}$ & $<10^{-5}$ \\
\bottomrule
\end{tabular}
\end{table}

Every $K$ shows a significant paired gain (Table~\ref{tab:kcurve}; the $K{=}10/20/40$ cells of this table are quoted from a second independent execution of the same locked protocol, while Tables~\ref{tab:main}, \ref{tab:anchor}, and \ref{tab:ablation} quote the first; the two executions agree within $0.25\pp$ on every shared cell---e.g., supervised $K{=}10$ $0.3385$ vs.\ $0.3409$, distilled $K{=}10$ $0.4192$ vs.\ $0.4185$---and every conclusion is unchanged under either run; the five per-$K$ paired $t$ tests all survive a Bonferroni correction across $K\in\{1,5,10,20,40\}$, largest adjusted $p{=}0.017$). The shape is deployment-relevant: at $K{=}1$ the geometric prior contributes little ($+1.13\pp$---a single sample per class cannot yet anchor the readout), from $K{=}5$ the gain activates ($+5.15\pp$), and it peaks around $K{=}10$--20 before converging with the control as both approach the feature-space ceiling at $K{=}40$ ($0.6310$ vs.\ $0.5899$, still $+4.11\pp$). \emph{Five labels per class is the activation threshold}---the practical minimum for the recipe.

\subsection{Target-composition ablation}\label{sec:results:ablation}
Which part of the geometry carries the gain? We re-pretrain with sliced targets: position only (51-d), position$+$spread without velocity (102-d), and the full 119-d.

\begin{figure}[!t]
\centering
\includegraphics[width=0.50\columnwidth]{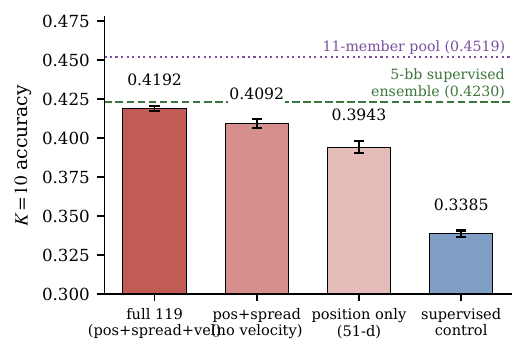}
\caption{Target-composition ablation at $K{=}10$ (5 seeds, mean $\pm$ std). Any geometric supervision dominates the supervised control.}
\label{fig:ablation}
\end{figure}

\begin{table}[!t]
\centering
\caption{Ablation over the geometric target (5 seeds, mean $\pm$ std).}
\label{tab:ablation}
\footnotesize
\begin{tabular}{@{}lrrr@{}}
\toprule
Target & $K{=}10$ & $K{=}20$ & $K{=}40$ \\
\midrule
full 119 (pos+spread+vel) & $\mathbf{0.4192\pm0.0016}$ & $0.5190$ & $0.6322$ \\
pos+spread 102 (no vel) & $0.4092\pm0.0028$ & $0.5165$ & $0.6329$ \\
position only 51 & $0.3943\pm0.0040$ & $0.5129$ & $0.6338$ \\
supervised control & $0.3385\pm0.0022$ & --- & --- \\
\bottomrule
\end{tabular}
\end{table}

Two readings (Table~\ref{tab:ablation}, Fig.~\ref{fig:ablation}). First, the ordering at $K{=}10$ is full $>$ no-velocity $>$ position-only: velocity contributes ${\sim}+1.0\pp$ and spatial spread ${\sim}+1.5\pp$ on top of position. Second---and more robust---\emph{every} geometric subset dominates the supervised control by a wide margin ($+5.6$ to $+8.1\pp$), and all three converge at $K{=}40$ ($0.633$--$0.634$). The headline is not the precise composition but the category: supervising the encoder to predict \emph{body geometry}, in almost any form, reorganizes the feature space so that few-shot binding works. The gain is not driven by one lucky feature choice.

A fifth arm completes the attribution. A \emph{preregistered shuffled-target control} runs the identical encoder, recipe, budget, and MSE loss, but globally permutes the skeleton descriptors across training samples---preserving every marginal statistic of the target while destroying which geometry belongs to which sample. The permuted target does not merely fail to help; it \emph{hurts}: $0.2889\pm0.0048$ at $K{=}10$, $-4.96\pm0.48\pp$ against the supervised control, negative in 5/5 seeds ($p=3\times10^{-5}$; preregistered support bar $+2\pp$). The $+8.07\pp$ gain is thus attributable to the sample-level alignment between each recording and the geometry it was performed with, not to regression-style pretraining or the MSE loss as such. A \emph{preregistered coherent non-geometric control} rules out the remaining alternative that mere target coherence drives the gain: replacing the skeleton target with a fixed random, learnable 119-dimensional embedding per (environment, subject) key---statistically matched but geometry-free---yields only $+0.83\pm0.38\pp$ (5/5 seeds positive, $p=0.011$; at $K{=}40$ it reaches $0.6327$, matching full geometry's $0.6322$). Neither the loss form nor coherence alone suffices at $K{=}10$; the evidence points to the geometric content of the target (a target that is both sample-aligned and geometry-free was not tested).

\subsection{External bridge: DATTA/WiFlexFormer under the locked protocol}\label{sec:bridge}
To test whether our conclusions are artifacts of our backbone, we invite an external, peer-reviewed state-of-the-art system into the locked protocol. DATTA~\cite{datta} (WACV 2026) proposes domain-adversarial training with test-time adaptation on WiFlexFormer~\cite{wiflexformer}---a lightweight Transformer for WiFi CSI with a convolutional stem, Gaussian positional encoding, and four encoder layers at ${\approx}40$k parameters, designed for cross-domain WiFi HAR. We run the \emph{as-released} official implementation with input adaptation only (114 subcarriers, 3 channels, $T{=}256$, 27 classes); all deviations from the official recipe are recorded in the released script (batch 64 vs.\ 8, 30 epochs vs.\ the Widar-specific 4000, augmentation skipped, and the class-balance prior set to uniform---their documented alternative, inert under the uniform prior).

\begin{table}[!t]
\centering
\caption{External bridge: WiFlexFormer with and without the domain-adversarial objective, under the locked 27-activity LODO protocol. The geometry-distillation row (5 encoder seeds, MSE regression to the 119-d skeleton target, frozen, identical rebinding) has no zero-label head; its gain is referenced to the seed-0 supervised anchor (Section~\ref{sec:discussion:sign}). Anchors: ResNet2D reference zero-label $0.2471$ (measured here); our paired lighter encoder, supervised control, zero-label $0.1745$ / $K{=}10$ $0.3385$; distilled $K{=}10$ $0.4192$.}
\label{tab:bridge}
\footnotesize
\begin{tabular}{@{}lrrrr@{}}
\toprule
Arm & zero-label & $K{=}10$ & $K{=}20$ & $K{=}40$ \\
\midrule
WiFlexFormer (sup) & $0.1713$ & $0.2846$ & $0.3165$ & $0.3555$ \\
WiFlexFormer + DAT & $0.1303$ & $0.2886$ & $0.3345$ & $0.3746$ \\
WiFlexFormer + geometry distill (5-seed) & --- & $0.2773\pm0.0078$ & $0.3156\pm0.0097$ & $0.3520\pm0.0113$ \\
\bottomrule
\end{tabular}
\end{table}

Three judgments, all pre-registered and all consistent with our narrative (Table~\ref{tab:bridge}):
\begin{enumerate}
\item \textbf{External collapse.} WiFlexFormer zero-label LODO is $0.1713$---at parity with our matched supervised control ($0.1745$) and below our ResNet2D reference's $0.2471$. The external peer-reviewed SOTA backbone collapses exactly as hard as every encoder we have measured under this protocol; the failure atlas gains an external member. (Its own protocols differ---Widar3.0-G6D joint room$+$subject shift at F1 $68.1\%$, and a 6-activity MM-Fi joint environment$+$participant shift at ACC $31.7\%$~\cite{datta}---so we claim no absolute comparability; we note only that its own reported MM-Fi cross-domain accuracy sits in the same low range, an independent corroboration that the collapse is a property of the observation layer rather than of our backbone.)
\item \textbf{Few-shot binding.} WiFlexFormer $K{=}10$ is $0.2846$, $-5.4\pp$ below our supervised control and $-13.5\pp$ below the distilled encoder: geometry-first pretraining remains the better use of the same $K$ labels against the best external architecture.
\item \textbf{Alignment, external method.} The DAT objective adds $+0.4\pp$ at $K{=}10$ and $+1.8$--$1.9\pp$ at $K{=}20/40$ over its own non-adaptive backbone. A purpose-built external alignment method therefore buys little with the same $K$ labels: the same labels lift the frozen distilled encoder by $+4.1\pp$ at $K{=}40$ (Table~\ref{tab:kcurve}), roughly twice what the adversarial objective recovers from its own backbone at that $K$.
\end{enumerate}

\subsection{A controlled test of the geometric-transform alternative}\label{sec:helmert}
Our method installs geometry through a \emph{learned} teacher. A published alternative installs it through a \emph{fixed} transform: TGT decomposes each antenna link's complex trajectory into a local center and a centered trajectory with an orthonormal Helmert basis, and reports that removing the transform costs $12.1\pp$ on Widar3.0~\cite{tgt}. If that transform were an effective substitute, our distillation would be one option among several; if it is not, the useful distinction is sharper---it is not \emph{geometry} that transfers but \emph{learned semantic geometry}. We tested the ingredient under our own protocol rather than inherit their numbers.

We pre-registered four arms and three decision bars before running. All arms share the same complex input, the same per-sample normalization, the same encoder and training recipe, the same support draws, and the same $K$-shot protocol; they differ only in which channels are presented. The \texttt{mag} arm is our magnitude pipeline; \texttt{helmert} appends the transform's center row (the per-link, per-subcarrier local complex mean) as two extra channels; \texttt{helmlift} appends only that center's magnitude, isolating the statistic from the Helmert algebra; \texttt{complex} presents the raw complex signal as two channels, testing whether the complex domain is the obstacle. Decision bars: R1, the Helmert arm beats \texttt{mag} at $K{=}10$ by at least $2\pp$; R2, \texttt{complex} is within $2\pp$ of \texttt{mag}; R3, the center statistic alone helps.

\begin{table}[!t]
\centering
\caption{Controlled test of the fixed geometric-transform alternative under our protocol (27-activity, four-environment LODO). All arms share encoder, recipe, normalization, support draws, and temporal stride 4; only the presented channels differ. Pre-registered bars: R1 $+2\pp$ (Helmert vs. magnitude), R2 $\pm2\pp$ (complex vs. magnitude), R3 positive (center statistic alone).}
\label{tab:helmert}
\footnotesize
\begin{tabular}{@{}lrrr@{}}
\toprule
Arm & $K{=}10$ & $K{=}20$ & $K{=}40$ \\
\midrule
\texttt{mag} (baseline) & $0.3058$ & $0.4014$ & $0.5359$ \\
\texttt{helmert} ($+$center row) & $0.2829$ & $0.3771$ & $0.5037$ \\
\texttt{helmlift} ($+$center magnitude) & $0.2903$ & $0.3866$ & $0.5146$ \\
\texttt{complex} (Re/Im only) & $0.2621$ & $0.3631$ & $0.4967$ \\
\bottomrule
\end{tabular}
\end{table}

All three pre-registered verdicts went against the transform (Table~\ref{tab:helmert}). R1 fails: the Helmert arm is $-2.29\pp$ below the magnitude baseline at $K{=}10$, not $+2\pp$ above it, and it is below at every $K$. R2 fails in the harmful direction: the complex-domain control is $-4.37\pp$ below magnitude, consistent with our earlier finding that the complex domain does not help on this dataset. R3 fails: the center statistic on its own is $-1.55\pp$. We archive this as a negative result and make no attempt to rescue it by scanning variants.

Two scope limits are essential. We implemented the transform's \emph{ingredient}---the center row of an orthonormal decomposition---as a fixed channel, not TGT's full tokenization front end with learnable queries and asymmetric attention; this is therefore a test of the geometric decomposition in isolation, not a reproduction of their system, and a full re-implementation could behave differently. And all arms here share a reduced temporal resolution (stride 4) to keep four streams within memory, so the absolute level sits below our main pipeline ($0.3058$ versus $0.3385$ for the supervised control) and the comparison is internal to this probe. Read within those limits, the result is informative rather than decisive: on our protocol, the ingredient that helps TGT does not help us, which makes the \emph{learned} part of our method---regressing a semantic descriptor from a skeleton teacher---the part doing the work.

\section{Discussion}

\subsection{Reading our numbers against the literature}
Table~\ref{tab:protocol} shows why the cross-environment literature reports numbers far above ours, and why that comparison does not transfer. The three strongest rows---Tac-Mamba's multimodal $95.31\%$, its radar-only $87.36\%$, and DUAL-Net's $94.83\%$---each buy their accuracy with supervision we do not have (a synchronized visual skeleton distilled into the encoder, an mmWave modality, or an RGB clip of the target user) plus full target-environment class labels. Ours is the only pure-RF, label-free row: its $0.2471$ reflects the joint difficulty of setting and modality. What the literature does not provide, and our experiments do, is the comparison that holds supervision form fixed: distilled geometry versus supervised training, same architecture, budget, and support draws. The $+8.07\pm0.20\pp$ gap at $K{=}10$ is that comparison.

\subsection{Why geometry works where alignment fails}
Our diagnosis is that alignment losses match \emph{observation statistics}---marginals, second moments, adversarial indistinguishability---while the room has destroyed the \emph{readout}: the mapping from features to classes. Matching statistics cannot restore a destroyed readout, which is why the zero-label wall survives an external, purpose-built adversarial method (at most $+1.9\pp$ even with $K$-shot binding; Section~\ref{sec:bridge}) and survives our own zero-label distillation attempt (Section~\ref{sec:attribution}). Geometry-first pretraining does not try to match anything across domains. It changes \emph{what the features are about}: instead of ``class-discriminative structure entangled with room multi-path,'' they are ``body geometry entangled with room multi-path''---and body geometry is the part that survives the move (Fig.~\ref{fig:spectrum}). The $K$ labels then rebind a readout on top of a surviving signal rather than re-estimate it through noise.

The controlled probe in Section~\ref{sec:helmert} sharpens this account rather than merely bordering it. A fixed geometric decomposition of the complex signal---a change to \emph{how the signal is represented}---left the cross-room problem unsolved on our protocol, and the complex domain itself was worse than magnitude. What worked was changing \emph{what the encoder is trained to predict}: a semantic descriptor that already encodes the action's body geometry, supplied by a teacher, so that the room-dependent component has nothing to attach to. The distinction is therefore between geometry that is \emph{available in the signal} and geometry that is \emph{installed as a learning target}. The boundary is not absolute---MORIC~\cite{moric} reports environment-robust recognition from a fixed delay--Doppler decomposition on its own protocol; what failed on ours was the specific Helmert ingredient we tested, not the category, whose front end we have not re-implemented. On our protocol the difference remains measurable: $-2.29\pp$ for the fixed transform against $+8.07\pm0.20\pp$ for distillation, each under its pre-registered bars (the probe's stride-4 comparability is internal to it, as disclosed in the Limitations).

\subsection{What determines the sign of the gain?}\label{sec:discussion:sign}
The paired gain is a property of the student encoder, and we have measured the boundary rather than assumed it. Three pre-registered probes apply the lightweight recipe verbatim to a stronger ResNet2D reference backbone we also evaluate under the same protocol, and locate where the sign is decided. First, a five-seed reversal: with pipeline fidelity confirmed by a direct-head zero-shot of $0.2451$ against the $0.2471$ measured anchor, ResNet2D shows supervised $K{=}10$ $0.3607\pm0.0050$ vs.\ distilled $0.3382\pm0.0049$---a gain of $-2.26\pm0.39\pp$ that is negative in 5/5 seeds (paired $t=-13.0$, $p=2\times10^{-4}$). Second, a regression-transfer diagnostic dissociates target-room decodability from binding utility: the lightweight student predicts target-room skeletons \emph{worse} than the source mean (target MSE $1.23$ vs.\ $0.91$ for ResNet2D, z units) yet benefits most from binding, while ResNet2D shows the opposite pairing---so whatever the prior contributes operates at the binding stage, not through literal geometric decodability on the target. Third, a four-point capacity dose--response scan (lightweight $0.62$M; width-doubled lightweight $1.42$M; width-halved ResNet2D $1.19$M; full ResNet2D $11.2$M) rules out capacity itself as the covariate: both lightweight-family points gain ($+8.07$ and $+8.95\pp$, each positive in 5/5 seeds) while both ResNet2D-family points lose ($-2.47$ and $-2.26\pp$, each negative in 5/5 seeds)---including the case where the losing ResNet2D-family model is \emph{smaller} than a gaining lightweight model (Spearman $\rho=0.0$ between $\log_{10}$ parameters and gain; with $n{=}4$ points this scan has limited power, and family co-varies with normalization and depth, so we read it as four-of-four family consistency rather than a fitted law). The sign of the gain was family-consistent across all four scanned points rather than budget-driven, and we leave a mechanistic account of this family dependence open. For deployment, the caution is actionable: validate the recipe on the intended student architecture first.

\subsection{Deployment recipe}
The recipe for a new room: (i) pretrain once on source rooms with skeleton annotation (no class labels needed); (ii) deploy the frozen encoder; (iii) collect $K{\ge}5$ labeled samples per class (270 recordings for 27 classes at $K{=}10$); (iv) fit StandardScaler $+$ LogReg on the support features. Expected accuracy (pretraining-seen subjects) is $0.34$ ($K{=}5$) to $0.42$ ($K{=}10$) to $0.52$ ($K{=}20$), against $0.29$--$0.45$ for the same budget without the geometric prior. When the target population includes subjects disjoint from pretraining, the measured regime is harsher: $0.2106\pm0.0016$ at $K{=}10$, with the geometric prior still contributing a residual $+2.65\pm0.10\pp$ over its control (Section~\ref{sec:results:stack}, Limitations). Where deployment cost permits, stacking five distilled encoders is the strongest configuration measured to date under this protocol ($0.4860$ at $K{=}10$; Section~\ref{sec:results:ens}).

\subsection{Limitations}
\begin{enumerate}
\item \textbf{Single benchmark.} All results are on MMFi (27 activity categories, 4 rooms), and we report no replication on a second dataset; a second cross-room dataset is the obvious next step, and we expect the geometric prior to be bounded by the same \emph{physical} environment shift. Room-disjoint evaluation is no longer unique to us (TGT~\cite{tgt} on Widar3.0/EHUNAM; Tac-Mamba~\cite{tacmamba} on MM-Fi LOEO), but neither protocol overlaps ours (27 classes, four environments, pure RF, zero- to few-label binding), so the open question is whether the geometry-first gain transfers to their protocols, not vice versa.
\item \textbf{A fixed geometric transform is not a substitute for learned distillation.} Our four-arm Helmert probe (Section~\ref{sec:helmert}) tests TGT's \emph{ingredient}, not their system: appending the center row as extra channels \emph{lowered} $K{=}10$ accuracy ($0.3058\to0.2829$; complex-domain control $0.2621$), under stride-4 comparability that is internal to the probe. What transfers across rooms for us is \emph{learned semantic geometry} regressed from a skeleton teacher, not an orthogonal decomposition applied to the signal; a full re-implementation of their front end remains future work.
\item \textbf{Teacher quality bound.} The descriptor is computed from MMFi's motion-capture skeleton; its quality bounds the prior. Environments without skeleton annotation require pretraining data collected elsewhere---precisely the deployment model we advocate.
\item \textbf{Relative geometry caveat.} Pelvis-relative framing removes absolute position/height but not all room-dependent geometry (e.g., occlusion patterns); the residual $0.0007$ LODO gap shows this is small for the descriptor, though its CSI-side readout is not perfect.
\item \textbf{Zero-shot remains dead.} Nothing in this paper improves the zero-label regime; the contribution is strictly about the efficiency of a few labels; the label-free route is closed---including our own two falsifications.
\item \textbf{Encoder dependence of the gain (measured, not assumed).} The headline gain holds on the lightweight student encoder only; on a stronger ResNet2D reference backbone the same recipe reverses ($-2.26\pm0.39\pp$, 5/5 seeds; Section~\ref{sec:discussion:sign}). A preregistered five-seed probe on the Transformer-style WiFlexFormer~\cite{wiflexformer} (Section~\ref{sec:bridge}) was inconclusive: distillation changed $K{=}10$ accuracy by $-0.7\pm0.8\pp$ on average (2/5 seeds positive, inside the pre-registered band; the control anchor is the bridge's single seed-0 supervised run, so per-seed gains are not paired), so whether the gain transfers to Transformer-style encoders remains open.
\item \textbf{The paired recipe was not swept for the supervised control.} Both arms share one recipe (30 epochs, AdamW at $10^{-3}$, batch 64, no augmentation), fixed before the comparison and never tuned per arm; we did not run a learning-rate or epoch sweep for the CE control. A from-scratch 27-way classifier typically needs a longer schedule than regression onto a well-conditioned 119-d target, so we cannot exclude that part of the $+8.07\pp$ gap reflects under-training of the control arm rather than the geometric prior. Paired tuning of the control is the first experiment we would run with additional budget.
\item \textbf{Protocol scope.} The external bridge (Section~\ref{sec:bridge}) adapts the official implementation with recorded deviations; absolute numbers across protocols (ours vs.\ DATTA's Widar3.0-G6D joint room$+$subject setting) are not comparable, and we quote their numbers only as context.
\item \textbf{Subject shift is harsher than room shift.} The main protocol's target-room subjects also appear in the source pretraining data; the strict subject-disjoint evaluation is reported alongside the main results (Section~\ref{sec:results:stack}). The geometric prior is room-invariant but only partially subject-invariant: descriptors that factor out room position do not factor out individual gesture habits.
\end{enumerate}

\section{Conclusion}

On cross-environment WiFi CSI activity recognition, we localized the failure: body-geometry semantics are environment-invariant (skeleton LODO gap $0.0007$), while the CSI observation layer collapses (gap $0.6915$), and no zero-label route---zero-label distillation or an external adversarial SOTA backbone---crosses the wall. We then showed what does: pretraining the CSI encoder to distill pelvis-relative skeleton geometry before the $K$-shot binding converts the same few labels into $+8.07\pm0.20\pp$ at $K{=}10$ (5/5 seeds) on the lightweight student encoder, for target-room subjects seen in pretraining (+2.65pp residual under strict subject-disjoint evaluation)---a gain we show to be encoder-dependent (reversing on a stronger ResNet2D student; Section~\ref{sec:discussion:sign})---trails a five-backbone supervised ensemble by $0.38\pp$ at $K{=}10$ (inside a preregistered $0.5\pp$ margin, though not an equivalence claim) and exceeds it by $+1.99/+4.36\pp$ at $K{=}20/40$, activates from five labels per class, is robust to the target's composition, and compounds under stacking ($0.4860$ at $K{=}10$). Our claim is deliberately bounded: the cross-environment axis is formalized by EchoCSI~\cite{echocsi}, geometric supervision of RF encoders exists in the mmWave and complex-CSI literature~\cite{tacmamba,tgt}, and readout adaptation onto a frozen representation is systematic in ReWiS~\cite{rewis}. What this paper contributes is the intersection---geometric distillation into a \emph{pure-CSI} encoder, on the 27-class four-environment LODO protocol, and the first systematic $K$-shot rebinding curve measured under it. The recipe is three lines: \emph{distill the geometry where annotation exists; freeze; rebind the readout where it does not.} All scripts, locked-protocol code, and per-run archives ship as a self-checking artifact attached to this submission, so that every reported number can be recomputed by a reviewer without external access.

\input{manuscript.bbl}

\end{document}